# Seeing Is Not Understanding: Where Vision–Language Models Fall Short in Surgical Video Analysis

Krirk Nirunwiroj, M.S.E.[1,2], Nikhil Sharma, M.S.E.[1,2§], Angad Sandhu, M.S.E.[1,2§], Kai Zhang, M.S.E.[1,2§], I. Dehshini Ali, MBChB, ScM[3], Vishal M. Patel, Ph.D.[4,5], Everardo Hernandez-Quintela, M.D., M.Sc.[3], S. Swaroop Vedula, M.B.B.S., M.P.H., Ph.D.[5*], Shameema Sikder, M.D.[3,5*], Daniel Khashabi, Ph.D.[1,2*]

**Affiliations**
1 - Center for Language and Speech Processing, Whiting School of Engineering, Johns Hopkins University
2 - Department of Computer Science, Whiting School of Engineering, Johns Hopkins University
3 - Wilmer Eye Institute, School of Medicine, Johns Hopkins University
4 - Department of Electrical and Computer Engineering, Whiting School of Engineering, Johns Hopkins University
5 - Malone Center for Engineering in Healthcare, Whiting School of Engineering, Johns Hopkins University

[§,] * Authors made equal contributions

**Key words:**
Artificial Intelligence, Machine Learning, Vision-Language Models, Large Language Models, Surgical Video Analysis

**Corresponding authors:**
S. Swaroop Vedula
Malone Center for Engineering in Healthcare, Johns Hopkins University,
340 Malone Hall
3400 N. Charles Street
Baltimore, MD, USA 21218
Email: swaroop@jhu.edu

Daniel Khashabi
Department of Computer Science, Johns Hopkins University,
Hackerman 316B
3400 N. Charles Street
Baltimore, MD, USA 21218
Email: dkhasha1@jhu.edu

**Acknowledgments:** This research was supported by grants from the National Institutes of Health, USA; 1R01EY033065 and 1R01EB038734. The content is solely the responsibility of the authors and does not necessarily represent the official views of the National Institutes of Health. The dataset used in this research was created with a grant from the Wilmer Eye Institute Pooled Professor’s Fund and an unrestricted research grant from Research to Prevent Blindness to the Wilmer Eye Institute.

# Abstract

**Background:** Vision–language models (VLMs) are increasingly used to analyze medical images and videos, but clinically grounded evidence about what these systems understand in surgical settings remains limited. A key barrier is the lack of a fine-grained taxonomy for surgical situation awareness that can characterize the capabilities of intelligent surgical systems. To address this, we developed PRISM (Progressive Reasoning and Intelligence Stratification Model for Surgical Data Science), a six-level taxonomy for evaluating surgical video analysis.

**Methods:** We constructed JHU-Rhexis-VideoQA, a capsulorhexis-focused benchmark of 799 video–question pairs built on deidentified cataract surgery videos from the Cataract-1K dataset. Expert cataract surgeons authored questions spanning six cognitive levels: recognizing, identifying, assessing, analyzing, critiquing, and reflecting. Candidate answers were assembled, and final TRUE/FALSE labels were obtained through tiered physician annotation with ophthalmologist adjudication. We defined a select-all-that-apply (SATA) verification task and measured mean per–video–question recall, precision, and F1.

**Results:** The benchmark contained 581 lower-level and 218 higher-level video–question pairs. Inter-annotator agreement was stronger for lower-level questions (per–video–question Cohen's $\kappa$ 0.75, 88.5% agreement) than for higher-level questions ($\kappa$ 0.49, 79.7%). On the SATA task, F1 ranged from 41.9% (random baseline) to 71.7% (Qwen3.5-27B). Performance was generally higher for lower cognitive levels and weaker for questions requiring analysis, critique, and reflection.

**Conclusions:** PRISM provides a clinically grounded, procedure-agnostic taxonomy for surgical situation awareness, demonstrated here through JHU-Rhexis-VideoQA. Current VLMs can recover many basic surgical facts, but performance degrades on questions requiring deeper reasoning about technique, consequences, and rationale, highlighting an important gap between present-day multimodal models and the level of understanding needed for reliable autonomous surgical feedback.

# Introduction

For more than 25 years, enabling intelligent systems that share situation awareness with humans in the operating room has been a defining challenge for engineering in surgery.[1] A taxonomy for situation awareness is necessary to understand and evaluate the capabilities of intelligent surgical systems. While Endsley’s three-level model of perception, comprehension, and projection provides a general framework for situation awareness in dynamic environments, it does not offer the granularity needed to evaluate intelligent surgical systems.[2] For example, projection concerns anticipating future states without any critical or reflective reasoning in a relevant surgical context. In fact, current methods in surgical data science typically address either perception, comprehension, or anticipation in isolation.[3,4] Recent advances in multimodal artificial intelligence (AI) methods now make it possible for intelligent systems to achieve situation awareness. However, progress is hampered by the lack of a fine-grained taxonomy to characterize the extent of situation awareness in intelligent surgical systems.

Surgical vision-language models (VLMs) illustrate how innovation is hampered by this gap. VLMs process visual input and respond in natural language.[5] In surgical data science, VLMs are being developed to address research questions such as vision-to-text, vision question answering (VQA), and video question answering (VideoQA).[6–8] Datasets for developing and benchmarking VLMs for these surgical applications are limited because they treat model perception, comprehension, and anticipation as one undifferentiated construct.[6,7] Consequently, a model that identifies instruments in a surgical image is credited in the same way as one that can judge whether the instrument was used correctly, explain why a maneuver was repeated, or anticipate downstream consequences. This conflation mischaracterizes the models and, together with limitations in the datasets, impedes research advances on methods and systems for surgical situation awareness.

To address these limitations, we developed the Progressive Reasoning and Intelligence Stratification Model (**PRISM**) for Surgical Data Science, a procedure- and method-agnostic taxonomy for evaluating surgical situation awareness (Figure 1). We instantiated the PRISM taxonomy with a VideoQA dataset for capsulorhexis, a critical step in cataract surgery (JHU-Rhexis-VideoQA). The dataset includes a library of questions and curated expert surgeons’ answers for capsulorhexis videos in the publicly available Cataract-1K dataset.[9] In this paper, we introduce the PRISM taxonomy and the JHU-Rhexis-VideoQA dataset, and benchmark contemporary VLMs to characterize their current strengths and gaps in surgical video understanding.

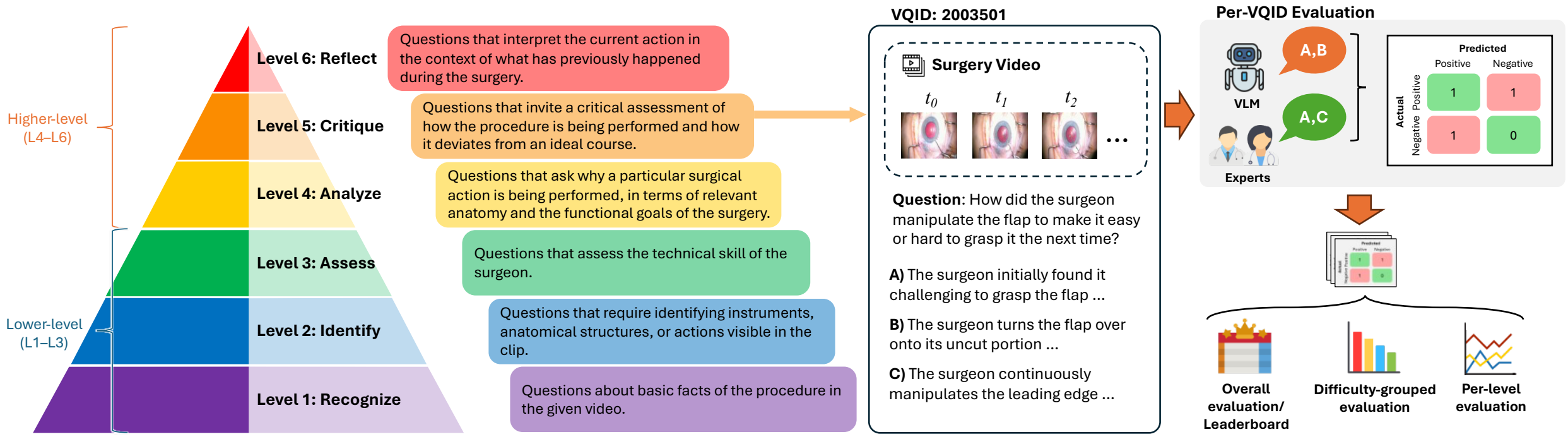

***Figure 1 The PRISM framework and select-all-that-apply (SATA) evaluation setup.*** *The six-level framework organizes cataract surgical VideoQA from lower-level perceptual understanding to higher-level reasoning: recognize, identify, assess, analyze, critique, and reflect. The figure also illustrates the SATA benchmark format, in which a model receives a surgical video clip, a question, and multiple candidate answers and must identify all fully correct responses for a given video–question pair.*

# Methods

This study was approved by the Johns Hopkins Institutional Review Board.

## Overall Study Design

The development of JHU-Rhexis-VideoQA followed four stages:

1. **Stage 1 – Data preparation:** identify capsulorhexis videos, design a six-level question framework, and pair questions with clips.
2. **Stage 2 – Candidate answer generation:** create and curate candidate natural-language answers for each video–question pair.
3. **Stage 3 – Tiered annotation and expert adjudication:** obtain final correctness labels through a multi-stage annotation process with medically trained annotators and ophthalmologist supervision.
4. **Stage 4 – Question answering evaluation:** define select-all-that-apply VideoQA tasks, specify evaluation metrics, and benchmark existing VLMs.

Each question was assigned a unique question ID (QID), each video–question pair a video–question ID (VQID), and each candidate answer a unique answer ID (AID).

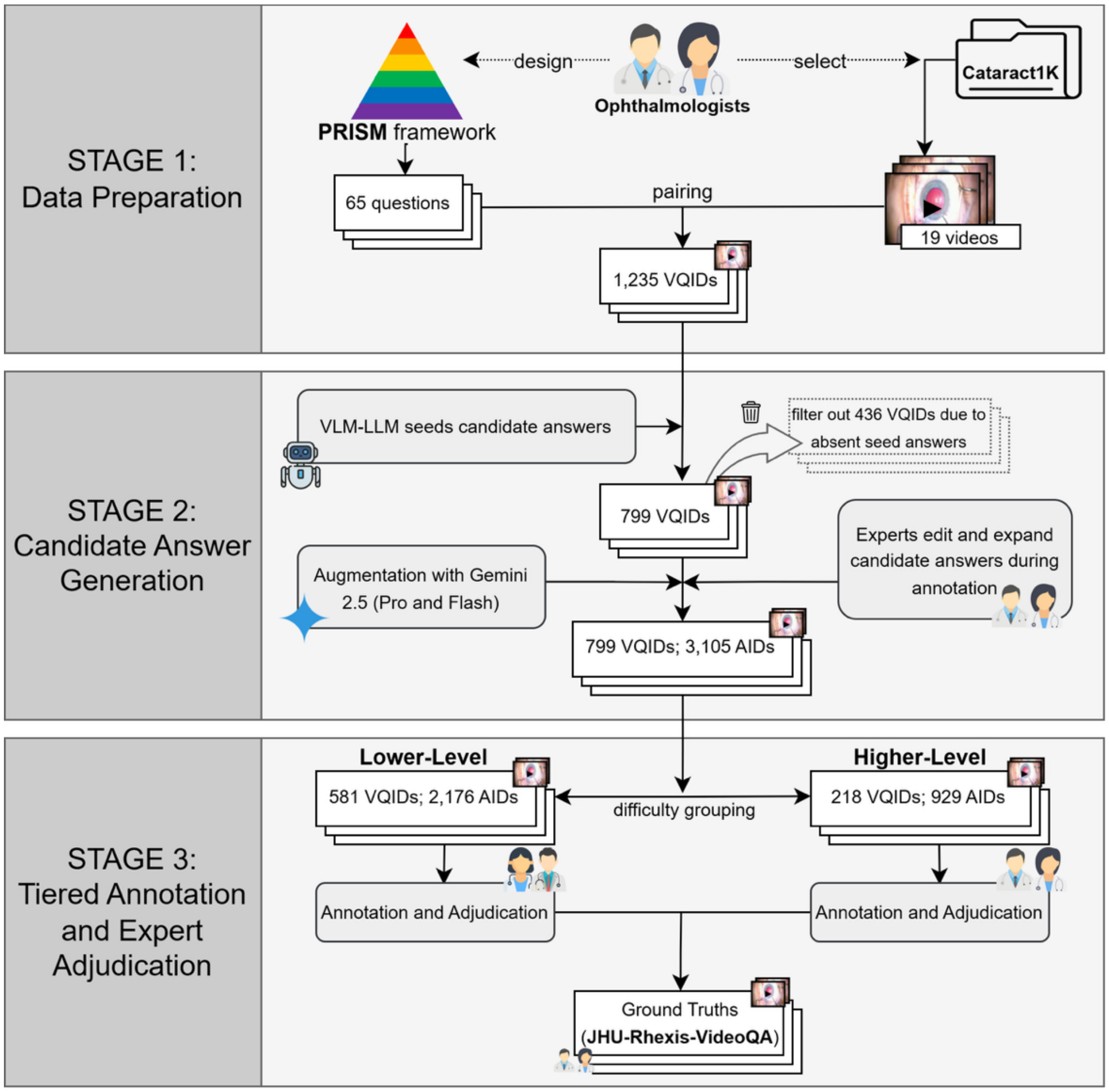

***Figure 2 Development pipeline for JHU-Rhexis-VideoQA.*** *The benchmark was constructed from deidentified cataract surgery videos by extracting capsulorhexis clips, designing expert-authored questions organized within PRISM framework, generating candidate answers, and performing tiered annotation with expert adjudication.*

## Stage 1: Data Preparation

### Source of Capsulorhexis Videos

We used a convenience sample of 19 videos in the Cataract-1K dataset and verified that they were complete and had sufficient visual quality to support question answering. The videos show cataract surgery and were recorded through the operative microscope. Using manual annotations for steps in the procedure,[10,11] we extracted the capsulorhexis step from the video. The capsulorhexis videos had an average duration of 37.2 seconds (standard deviation = 7.3 seconds, range = 22.2 to 50.5 seconds; Figure S2).

### The PRISM Framework for Surgical Data Science

We developed PRISM as a multi-level framework to organize questions about surgical video into six levels of cognitive demand (Figure 1). The six levels in PRISM shown below describe an incremental progression of model behavior commensurate with cognitive demand expected of a system or human with surgical situation awareness. The six levels in PRISM are as follows:

1. **Recognize**: detect the presence of broad procedural content, objects, actions, or scene elements.
2. **Identify**: name or characterize visible instruments, structures, directions, or observable properties.
3. **Assess**: judge directly observable aspects of technical execution or performance quality.
4. **Analyze**: describe how an action was carried out or how technical behavior unfolded in the clip.
5. **Critique**: judge whether technical decisions, force control, or strategy were appropriate.
6. **Reflect**: account for why events occurred or why repeated maneuvers were necessary.

Unlike Endsley’s taxonomy for situation awareness, PRISM is granular and contextualized for applications in surgical data science. At the lower end, the recognize and identify levels correspond to tasks such as semantic segmentation of surgical video. At the upper end, the critique and reflect levels require the kind of sophisticated reasoning that expert surgeons apply when evaluating technique.

One expert cataract surgeon authored 65 questions and assigned them to one of the six levels in the PRISM framework. The 65 questions are provided in Table S1. This process resulted in a total of 1,235 video–question pairs (19 videos, 65 questions each), indexed with the VQID. For some analyses, we grouped Levels 1–3 as lower-level cognitive demands and Levels 4–6 as higher-level cognitive demands.

## Stage 2: Candidate Answer Generation

For each video–question pair, indexed by VQID, we constructed a set of candidate answers (indexed by AID) using three sources, then curated them into a final pool of 2–12 AIDs per VQID:

1. **Source A – Seed candidate answers from VLM–LLM narratives.**
   To generate seed candidate answers (AIDs), we divided each capsulorhexis video into overlapping short segments and used VLMs (GPT-4o, Qwen2, InternVL2) to produce frame-level descriptions. We then synthesized these descriptions into an overall narrative analysis using GPT-4-turbo and prompted it to answer each question based solely on the synthesized narrative. The resulting answers served as seed candidate AIDs.
2. **Source B – Augmentation with Gemini 2.5 (Pro and Flash).**
   For VQIDs with fewer than three seed answers (excluding yes/no questions), we used high-capacity multimodal models (e.g., Gemini 2.5 variants) to propose additional candidates. The models were given the video clip and question and asked to generate plausible answers. We sampled and filtered these outputs to obtain a minimum of three candidate AIDs per VQID while preserving diversity in content and correctness.
3. **Source C – Expert editing and expansion during annotation.**
   During Stage 3, human annotators could edit candidate answer text for clarity and add new AIDs when they identified missing correct answers or clinically plausible incorrect statements (for example, common misconceptions).

The resulting pool of AIDs for each VQID thus included a mixture of model-generated and expert-approved answers along with expert-edited answers, spanning both correct and incorrect statements. This process of creating candidate answers led to the exclusion of 436 VQIDs because no seed answer could be generated from VLM-LLM narratives. Of the 799 VQIDs with one or more candidate answers, 581 belonged to the lower-level group and 218 to the higher-level group. The lower-level set included 2,176 candidate answers, and the higher-level set included 929 candidate answers (Figure 2).

## Stage 3: Tiered Annotation and Expert Adjudication

Four annotators participated in labeling each AID as TRUE or FALSE: two ophthalmology experts and two physicians without subspecialty ophthalmology training. Before primary annotation began, all annotators completed a calibration session in which they independently labeled a shared set of 15 video–question–answer items. Disagreements were reviewed as a group, and labeling guidelines were refined to resolve ambiguities — particularly around the threshold for “fully correct” versus “partially correct” candidate answers. This calibration set was excluded from the final benchmark.

For lower-level items, the two physicians performed primary labeling, with an overlapping subset double-annotated for agreement estimation. Disagreements were reconciled, and an ophthalmology expert independently reviewed a subset for agreement analysis. For higher-level items, one ophthalmology expert performed primary labeling and a second ophthalmology expert independently labeled a subset to estimate reliability for higher-order reasoning questions. Final labels were determined through expert adjudication using access to the video clip, the question, and all candidate answers associated with each item.

For inter-annotator agreement, we report Cohen’s kappa ($\kappa$) and percent agreement in two ways: overall agreement across all answer options, and per–video–question agreement computed within each item and then averaged across items. The latter approach reduces the influence of items with many candidate answers and matches the normalization used in downstream model evaluation (Table 1).

## Stage 4: Question Answering Evaluation

### Common Evaluation Setup

To provide baseline performance, we evaluated a panel of off-the-shelf VLMs, including proprietary multimodal models (e.g., GPT-5.2), medical-oriented open models (e.g., MedGemma), and general-purpose open-source multimodal models (e.g., Qwen3.5 and InternVL families). All models were treated as frozen; we did not fine-tune or otherwise train models on JHU-Rhexis-VideoQA.

For each VQID, models received the capsulorhexis video clip as a sequence of frames (1 frame per second), the natural-language question, and the full set of candidate answers associated with that VQID. Sampling temperature was set to 0.2 across all models to promote consistent and reproducible outputs.

### Task Definition and Model Prompting

The primary task is a select-all-that-apply (SATA) VideoQA task. For each VQID, the model is provided with the clip, the question, and all candidate AIDs. The model must decide, for each AID, whether it is correct given the clip and question. We format this as a multiple-choice prompt and ask the model to return the letters of all fully correct options, for example: “Given the video and question, which of the following options are fully correct? List only the letters of the fully correct choices, comma-separated (e.g., A, C). If none are correct, write: None.” Model outputs are parsed into binary predictions (correct or incorrect) for each AID, yielding a multi-label classification for each VQID.

As a sanity check, we also evaluated each model under a no-video condition in which the video frames were removed from the prompt while all other inputs remained identical, to verify that the benchmark requires visual information and cannot be solved from language priors alone.

### Metrics

We compute performance at the level of VQIDs and then average across VQIDs to obtain dataset-level scores. For each VQID $v$, let $TP_v$, $FN_v$, $TN_v$, and $FP_v$ denote the counts of true positives, false negatives, true negatives, and false positives over its AIDs. We define:

$$Recall_v = \frac{TP_v}{TP_v + FN_v}, \quad Precision_v = \frac{TP_v}{TP_v + FP_v}, \quad F1_v = \frac{2 \cdot Recall_v \cdot Precision_v}{Recall_v + Precision_v},$$

with the convention that $F1_v = 0$ when both recall and precision are zero.

Dataset-level metrics are then obtained by averaging across VQIDs:

$$Recall = \frac{1}{N} \sum_{v=1}^{N} Recall_v, \quad Precision = \frac{1}{N} \sum_{v=1}^{N} Precision_v, \quad F1 = \frac{1}{N} \sum_{v=1}^{N} F1_v$$

where $N$ is the number of VQIDs included in the average. This per-VQID normalization prevents VQIDs with many AIDs from dominating the aggregate statistic and mirrors the way we compute inter-annotator agreement. In addition to overall metrics, we compute recall, precision, and F1 separately for each question level (1 to 6) and for each reasoning tier (Levels 1 to 3 vs. 4 to 6), with 95% confidence intervals based on a normal approximation for recall and precision and bias-corrected and accelerated (BCa) bootstrap intervals for F1.

# Results

## Reliability of benchmark labels

Inter-annotator agreement was stronger for lower-level questions than for higher-level questions (Table 1). For lower-level items, overall Cohen’s $\kappa$ was 0.65 with 82.7% agreement, and per–video–question $\kappa$ was 0.75 with 88.5% agreement. For higher-level items, overall $\kappa$ was 0.60 with 80.0% agreement, and per–video–question $\kappa$ was 0.49 with 79.7% agreement. These results suggest that questions centered on recognition, identification, and directly observable assessment can be labeled with substantial reliability, whereas questions requiring deeper analysis, evaluation, or explanation introduce more clinically plausible variability.

***Table 1 Inter-annotator agreement for candidate-answer correctness labels**. Agreement is shown separately for lower-level questions (Levels 1–3) and higher-level questions (Levels 4–6), using both overall agreement across all candidate answers and per-video–question pair (VQID) agreement averaged across items.*

| Reasoning tier | Validation subset | Unit of analysis | Cohen’s κ | Agreement, % |
| --- | --- | --- | --- | --- |
| Lower-level questions (Levels 1–3) | 118 VQIDs / 594 AIDs | Overall across all candidate answers (AIDs) | 0.65 | 82.7 |
| | | Per-video–question pair (VQID), averaged across items | 0.75 | 88.5 |
| Higher-level questions (Levels 4–6) | 56 VQIDs / 290 AIDs | Overall across all candidate answers (AIDs) | 0.60 | 80.0 |
| | | Per-video–question pair (VQID), averaged across items | 0.49 | 79.7 |

## Overall SATA performance

Across all models, recall ranged from 48.2% for the random baseline to 81.8% for Qwen3.5-27B. Precision ranged from 42.7% for the random baseline to 68.7% for Qwen3.5-27B, and F1 ranged from 41.9% to 71.7%, with the highest overall F1 achieved by Qwen3.5-27B (Table 2; Figure S1).

Among the strongest overall performers, Qwen3.5-27B achieved the highest F1 at 71.7% (81.8% recall, 68.7% precision), followed by Qwen3.5-9B at 65.1% and Qwen3.5-4B at 62.5%. Within the Qwen3.5 family, scaling from 4B to 9B to 27B parameters yielded consistent improvements across all three metrics, suggesting that model capacity contributes meaningfully to surgical video comprehension. GPT-5.2 and InternVL3.5-8B were comparatively balanced, with F1 of 59.9% and 59.1% respectively. The MedGemma family showed a distinctive profile. MedGemma-27B produced the highest recall among all MedGemma variants at 78.6% but lower precision at 53.0%, reflecting a tendency to over-endorse candidate statements, while MedGemma-4B was more conservative at 57.9% F1. This pattern has direct clinical implications. In a surgical feedback setting, a model that over-endorses incorrect statements may appear knowledgeable while still generating unsafe or misleading guidance. High recall without commensurate precision is therefore insufficient for applications that require dependable discrimination between correct and incorrect surgical claims.

Taken together, these results indicate that current VLMs can recover a meaningful portion of correct surgical statements, but even the strongest models remain far from near-perfect discrimination between correct and incorrect candidate answers. The lower versus higher difficulty breakdown is visualized in Figure S1.

To verify that the benchmark genuinely requires visual information, we evaluated all models under a no-video condition in which video frames were removed from the prompt. Performance dropped consistently across all models, confirming that the task cannot be solved from the question and candidate answers alone (Table S3). GPT-5.2 showed the largest decline, with F1 falling from 59.9% to 21.6%, while Qwen3.5-9B dropped from 65.1% to 58.3%. The magnitude of the drop varied. MedGemma-27B declined only modestly from 59.5% to 57.2%, likely reflecting the same indiscriminate endorsement pattern observed in its standard evaluation rather than genuine visual grounding.

***Table 2 Overall SATA performance on JHU-Rhexis-VideoQA.*** *Overall model performance is reported using mean per–video–question recall, precision, and F1 for the select-all-that-apply benchmark task. Results summarize each model’s ability to distinguish fully correct from incorrect candidate answers across all video–question pairs.*

| Model | Recall (%) | Precision (%) | F1 (%) |
| --- | --- | --- | --- |
| GPT-5.2 | 59.5 (56.1 to 62.9) | 63.8 (60.5 to 67.2) | 59.9 (56.9 to 62.8) |
| InternVL3.5-14B | 60.2 (56.8 to 63.6) | 60.3 (56.9 to 63.7) | 58.1 (55.2 to 61.0) |
| InternVL3.5-8B | 61.6 (58.3 to 65.0) | 61.3 (57.9 to 64.7) | 59.1 (56.3 to 61.9) |
| InternVL3.5-4B | 57.4 (54.0 to 60.9) | 54.6 (51.2 to 58.1) | 54.1 (51.2 to 57.1) |
| MedGemma-1.5-4B | 64.5 (61.2 to 67.8) | 54.4 (50.9 to 57.8) | 53.8 (51.5 to 56.2) |
| MedGemma-27B | 78.6 (75.8 to 81.5) | 53.0 (49.5 to 56.5) | 59.5 (57.1 to 61.9) |
| MedGemma-4B | 61.0 (57.6 to 64.4) | 60.8 (57.4 to 64.2) | 57.9 (55.2 to 60.6) |
| Qwen3.5-27B | **81.8 (79.1 to 84.5)** | **68.7 (65.5 to 71.9)** | **71.7 (69.4 to 74.0)** |
| Qwen3.5-9B | 70.9 (67.7 to 74.0) | 63.9 (60.6 to 67.2) | 65.1 (62.5 to 67.7) |
| Qwen3.5-4B | 67.4 (64.1 to 70.6) | 63.6 (60.3 to 67.0) | 62.5 (59.6 to 65.4) |
| Random | 48.2 (44.7 to 51.6) | 42.7 (39.3 to 46.2) | 41.9 (39.3 to 44.5) |

## Performance across PRISM cognitive levels

Performance varied substantially by cognitive level (Figure 3; Table S2). In general, models were strongest on the earliest levels of the framework, especially those centered on recognition and identification, and weaker on levels that demanded deeper analysis, critique, or reflection.

Qwen3.5-27B, the strongest overall model, illustrates this pattern. Its F1 was 94.0% at Level 1 but declined to 65.7% at Level 2, 60.5% at Level 3, and 56.8% at Level 4, before partially recovering to 66.7% at Level 5 and dropping again to 52.8% at Level 6. Despite achieving the highest F1 at every level, Qwen3.5-27B still lost more than 40 percentage points between its best and worst levels, underscoring that scaling alone does not resolve the gap between perceptual and reasoning tasks. GPT-5.2 showed an even steeper decline, with F1 falling from 83.6% at Level 1 to 33.5% at Level 4 before partially recovering to 49.8% at Level 5. This partial recovery at higher levels may reflect differences in question format. Critique and Reflect questions often involve evaluative judgments with a more constrained set of plausible answers, which may align better with the model’s language-level reasoning strengths than the fine-grained perceptual discrimination required at Levels 3 and 4.

Qwen3.5-9B and Qwen3.5-4B showed a similar trend, with their strongest F1 values at Levels 1 and 5 but weaker performance at Levels 4 and 6. Within the InternVL family, performance was relatively stable across middle levels but still fell at the highest explanatory level. For example, InternVL3.5-8B reached 64.7% F1 at Level 5 but only 52.0% at Level 6.

The MedGemma models again showed the same recall-precision asymmetry seen in the overall results. MedGemma-27B maintained high recall across levels (72.4% to 83.5%) but precision fell sharply at higher cognitive levels (36.2% at Level 4, 34.9% at Level 6), yielding only moderate F1 despite very high recall.

Overall, these level-specific results support the central motivation of the framework: model performance is not uniform across types of surgical questions. Current systems are better at perceiving what is present than at reasoning about why a maneuver was necessary, whether it was technically appropriate, or how procedural choices affected downstream execution.

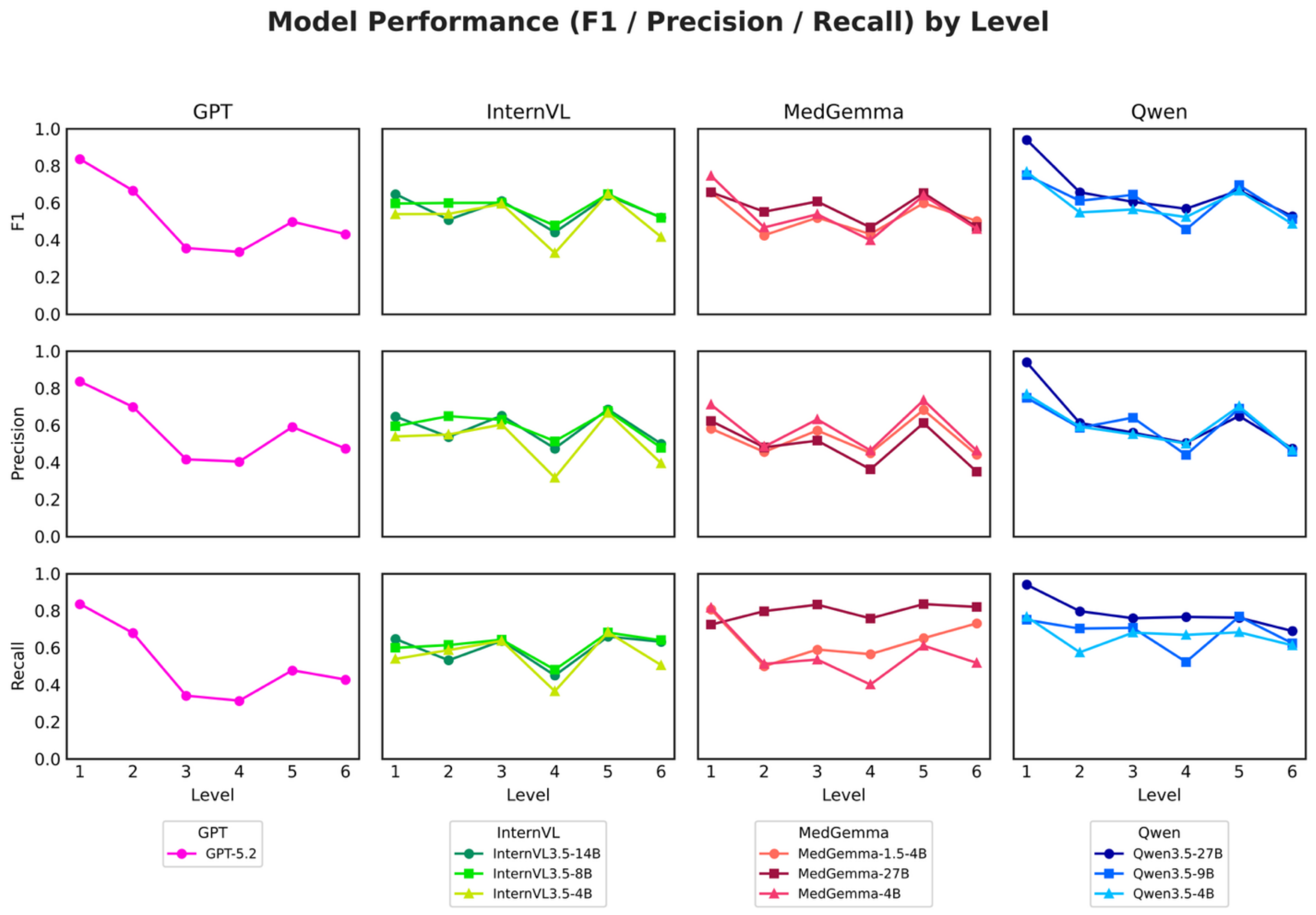

***Figure 3 Model performance across levels in the PRISM taxonomy**. Recall, precision, and F1 are shown by cognitive level to illustrate how model performance varies across progressively more demanding categories of surgical understanding. Across model families, performance is generally stronger on lower-level perceptual questions and weaker on higher-level questions requiring analysis, critique, or reflection.*

## Discussion

Our work provides the PRISM taxonomy, the JHU-Rhexis-VideoQA benchmark for surgical VideoQA, and an evaluation of contemporary VLMs on this benchmark. By creating the JHU-Rhexis-VideoQA using PRISM, we reframe surgical VideoQA around a hierarchy of cognitive demands. Our evaluation shows that modern VLMs perform comparatively well on questions requiring recognition and identification but degrade when the task shifts toward higher-order cognitive tasks such as analysis, critique, and reflection. Even the strongest model we evaluated, Qwen3.5-27B, lost more than 40 percentage points in F1 between Level 1 and its weakest level, demonstrating that current scaling trends have not yet closed this gap.

This distinction matters for clinical use. High-stakes applications such as autonomous surgical robotics do not simply require a model to recognize an instrument or a phase; they require it to judge whether the instrument was used appropriately, whether forces were controlled well, and why corrective maneuvers became necessary. Our results suggest that these higher-level capabilities remain substantially underdeveloped.

The PRISM taxonomy improves interpretability. A model that performs well at Levels 1 and 2 but poorly at Levels 5 and 6 may still be useful for descriptive assistance or preliminary annotation, but it would be unsuitable for autonomous coaching or evaluative feedback. This links model capability directly to the progression of cognitive demands expected of a system with surgical situation awareness.

The SATA design further strengthens the benchmark. Because models must evaluate each candidate statement rather than select a single best answer, the task exposes both omission errors and over-endorsement errors. This is especially important in clinical settings, where a model that marks too many statements as correct may appear knowledgeable while still making unsafe judgments. The contrast between the Qwen family and some MedGemma variants illustrates this point. Similar or high recall does not necessarily imply dependable surgical reasoning if precision remains limited. The video-ablation analysis further supports the benchmark’s validity. All models showed reduced performance when video was withheld, with some models such as GPT-5.2 declining sharply, confirming that the task requires genuine engagement with the visual content rather than reliance on language priors alone.

Although JHU-Rhexis-VideoQA instantiates PRISM for capsulorhexis, the taxonomy may be applied to other surgical procedures. The six cognitive levels are not procedure-specific; they describe a progression from perceptual recognition to causal explanation that applies wherever surgical skill can be decomposed into observable actions, technical decisions, and their consequences. The four-stage pipeline we describe imposes requirements that are demanding but transferable: a set of video clips with identifiable temporal scope, access to domain experts for question authorship and adjudication, and a willingness to treat correctness as a multi-label rather than single-answer problem. The same framework could in principle be applied to other technically demanding operative steps such as vessel anastomosis, intracorporeal suturing, or robotic dissection near critical structures, where the gap between perceiving what happened and reasoning about why it happened is consequential. We view JHU-Rhexis-VideoQA as a proof of concept for this broader agenda, and we hope the PRISM taxonomy will serve as a reusable scaffold and a catalyst for innovation in the surgical AI community.

## Limitations

This study has several limitations. First, while capsulorhexis is a critical step in commonly performed cataract surgery, the benchmark focuses only on this single step within a subset of surgeries from a single underlying dataset. Second, annotations were obtained from a limited number of expert and physician annotators. Third, we evaluated a finite panel of models under a fixed prompting setup and without fine-tuning. Finally, the benchmark measures question-answering performance rather than direct downstream clinical benefit. Future work should extend PRISM to additional surgical phases and procedures, incorporate broader multi-institutional expert input, and test whether improvements on the benchmark translate into safer or more useful surgical support systems.

# Conclusion

PRISM provides a clinically grounded, procedure-agnostic taxonomy for surgical situation awareness, organizing evaluation around a six-level progression from recognition to explanation. Instantiated here as JHU-Rhexis-VideoQA, the benchmark makes clear that current VLMs are not uniformly competent across types of surgical reasoning. They perform best on lower-level perceptual questions and remain substantially weaker on higher-level questions that require analysis, evaluation, and explanation. As a result, current models may be useful as assistive tools, but they remain far from the level of understanding required for reliable autonomous surgical feedback or assessment. We hope PRISM serves as a reusable framework that the surgical AI community can apply and build upon across procedures and clinical contexts.

# *Supplemental Appendix*

## Supplementary Data

JHU-Rhexis-VideoQA will be made publicly available soon as three comma-separated value files (Supplementary Data Files 1, 2, and 3). The benchmark annotations will be released under a Creative Commons Attribution 4.0 International license (CC BY 4.0). Users must also comply with the terms of the Cataract-1K dataset when accessing the source videos; the benchmark does not redistribute video files, which are available directly from the Cataract-1K repository.

## Supplementary Data File 1: Rhexis_items.csv

This file contains one row per video–question pair and has five columns. The `vqid` column is the unique identifier for each video–question pair, formatted as a concatenation of the video case number and the question ID (e.g., 2003100 corresponds to video case_2003 and QID 100). The `qid` column is the question identifier; the hundreds digit encodes the PRISM cognitive level, such that QIDs 100–118 correspond to Level 1 (Recognize), 200–217 to Level 2 (Identify), 300–312 to Level 3 (Assess), 400–403 to Level 4 (Analyze), 500–506 to Level 5 (Critique), and 600–603 to Level 6 (Reflect). The `level` column explicitly states the PRISM cognitive level (1 to 6) for each video–question pair as a convenience for filtering. The `video_name` column contains the Cataract-1K case identifier for the source video (e.g., case_2003), enabling direct linkage to the corresponding video file in the Cataract-1K repository. The `question` column contains the full text of the question as authored by expert surgeons.

## Supplementary Data File 2: Rhexis_answers.csv

This file contains one row per candidate answer and has four columns. The `aid` column is the unique identifier for each candidate answer, formatted as `{vqid}-{index}` (e.g., 2003100-01 is the first candidate answer for VQID 2003100). The `vqid` column links each candidate answer to its corresponding video–question pair in Rhexis_items.csv. The `answer_text` column contains the full text of the candidate answer. The `label` column contains the ground-truth correctness judgment as determined by expert adjudication, where 1 indicates a fully correct answer and 0 indicates an incorrect answer.

## Supplementary Data File 3: Rhexis_questions.csv

This file contains one row per expert-authored question (65 rows) and corresponds to Table S1. The `qid` column is the question identifier and links to the `qid` column in Rhexis_items.csv. The `level` column records the PRISM cognitive level (1 to 6), and the `level_name` column gives its name. The `question` column contains the question text, identical to the text in Rhexis_items.csv. The `in_benchmark` column is 1 if the question has at least one video–question pair in the benchmark and 0 otherwise, and the `n_vqids` column gives the number of video–question pairs for the question. QIDs 307, 400, and 600 have no video–question pairs in the benchmark because all of their pairs were excluded during candidate answer generation.

**Table S1. Full inventory of expert-authored questions in JHU-Rhexis-VideoQA**. The supplementary table lists all benchmark questions, their cognitive levels within the PRISM framework, and the question text used to construct video–question pairs.

| NO. | QID | Level | Question |
| --- | --- | --- | --- |
| 1 | 100 | 1 | Is this video about cataract? |
| 2 | 101 | 1 | Is there any appearance of viscoelastic? |
| 3 | 102 | 1 | Is there any appearance of microutratas or utratas? |
| 4 | 103 | 1 | Is there any appearance of forceps? |
| 5 | 104 | 1 | Was there a flap created? |
| 6 | 105 | 1 | Did the video show a cystotome? |
| 7 | 106 | 1 | Is there any appearance of surgery? |
| 8 | 107 | 1 | Is there any appearance of the eye? |
| 9 | 108 | 1 | Is there any appearance of tearing a flap? |
| 10 | 109 | 1 | Is there any appearance of an instrument? |
| 11 | 110 | 1 | Is there any appearance of an incision? |
| 12 | 111 | 1 | Is there any appearance of a wound? |
| 13 | 112 | 1 | Does the video have any appearance of the surgeon? |
| 14 | 113 | 1 | Does the video show the difficulty of any instrument getting in the eye? |
| 15 | 114 | 1 | Does the entire video show cataract surgery? |
| 16 | 115 | 1 | Does the video show the skill of any action performed? |
| 17 | 116 | 1 | Is there any appearance of fluid or liquid leaking? |
| 18 | 117 | 1 | Is this video about capsulorhexis? |
| 19 | 118 | 1 | Is there appearance of rhexis? |
| 20 | 200 | 2 | How was the cystotome introduced through the incision? |
| 21 | 201 | 2 | How long was the initial capsular incision? |
| 22 | 202 | 2 | What was the shape of the rhexis? |
| 23 | 203 | 2 | What is the name of the instrument used to initiate the rhexis? |
| 24 | 204 | 2 | Did the forceps grab the flap? |
| 25 | 205 | 2 | What type of cataract was shown in the video? |
| 26 | 206 | 2 | Is the flap being torn clockwise or counter-clockwise? |
| 27 | 207 | 2 | How much striation of the cornea was caused by instrument manipulation? |
| 28 | 208 | 2 | Was the capsule pulled and ripped? |
| 29 | 209 | 2 | How smooth was the instrument motion when tearing the flap? |
| 30 | 210 | 2 | Was viscoelastic injected into the eye? |
| 31 | 211 | 2 | Was the surgery in the eye? |
| 32 | 212 | 2 | Was an instrument inserted into the eye? |
| 33 | 213 | 2 | Was an instrument removed or pulled out from the eye? |
| 34 | 214 | 2 | Did the surgeon tear the capsule? |
| 35 | 215 | 2 | Did the surgeon hold the flap to tear the capsule? |
| 36 | 216 | 2 | Did the surgeon tear the flap by pulling it or pushing on it? |
| 37 | 217 | 2 | Was the flap regrasped or regrabbed? |
| 38 | 300 | 3 | How well was the eye centered in the field of view? |
| 39 | 301 | 3 | How well did the instrument avoid disrupting the anterior cortex? |
| 40 | 302 | 3 | How well was the instrument kept in the center of the corneal incision? |
| 41 | 303 | 3 | How effectively was the flap initiated? |
| 42 | 304 | 3 | How easily was the flap subsequently grabbed with Utrada forceps? |
| 43 | 305 | 3 | How well was the flap engaged in the forceps when imitating the propagation of the flap? |
| 44 | 306 | 3 | How closely was the flap grasped relative to the leading edge of the tear? |
| 45 | 307 | 3 | Was the distance of the leading edge of the pupillary margin constant during the rhexis? |
| 46 | 308 | 3 | How carefully was the instrument removed through the cornea? |
| 47 | 309 | 3 | How well was the rhexis diameter maintained? |
| 48 | 310 | 3 | Was the surgeon performing the surgery an expert or a novice? |
| 49 | 311 | 3 | How skillfully did the surgeon form or start the capsulorhexis? |
| 50 | 312 | 3 | How skillfully did the surgeon propagate and complete the capsulorhexis? |
| 51 | 400 | 4 | How often were corneal stria created? |
| 52 | 401 | 4 | How accurately was the cystotome used to cut along the capsular plane? |
| 53 | 402 | 4 | How was the flap propagated? |
| 54 | 403 | 4 | How was the flap completed? |
| 55 | 500 | 5 | How did the surgeon’s technical skill affect their instrument handling? |
| 56 | 501 | 5 | How did the surgeon manipulate the flap to make it easy or hard to grasp it the next time? |
| 57 | 502 | 5 | How did the surgeon’s choice of orientation of the incision affect their ability to tear it under the wound (sub-incisional)? |
| 58 | 503 | 5 | Did the surgeon appropriately control forces when they were tearing in the quadrant opposite the main wound? |
| 59 | 504 | 5 | How did the surgeon control forces on the instrument to prevent the tear from running out? |
| 60 | 505 | 5 | How did the surgeon control forces on the instrument to achieve the intended size of rhexis? |
| 61 | 506 | 5 | Did the surgeon achieve an appropriate size rhexis? |
| 62 | 600 | 6 | How well was instrument range of motion preserved through the corneal incision? |
| 63 | 601 | 6 | How well was the flap position maintained to facilitate propagation of the tear? |
| 64 | 602 | 6 | Why did the surgeon have to grasp the flap multiple times? |
| 65 | 603 | 6 | Explain the number of tears the surgeon took to complete the rhexis? |

**Table S2. Level-specific model performance on JHU-Rhexis-VideoQA.** Supplementary results are reported by cognitive level using mean per–video–question recall, precision, and F1 with 95% confidence intervals.

| Model | Level | Recall (%) | Precision (%) | F1 (%) |
|---|---|---|---|---|
| GPT-5.2 | 1 | 83.6 (78.9 to 88.4) | 83.6 (78.9 to 88.4) | 83.6 (78.7 to 88.6) |
| | 2 | 67.9 (61.5 to 74.2) | 69.9 (63.6 to 76.1) | 66.6 (61.2 to 71.9) |
| | 3 | 34.1 (26.3 to 41.9) | 41.6 (33.5 to 49.7) | 35.6 (28.9 to 42.3) |
| | 4 | 31.4 (19.3 to 43.4) | 40.4 (27.6 to 53.1) | 33.5 (23.4 to 43.6) |
| | 5 | 47.8 (38.5 to 57.1) | 59.1 (49.9 to 68.2) | 49.8 (42.2 to 57.3) |
| | 6 | 42.8 (29.1 to 56.5) | 47.4 (33.6 to 61.2) | 43.1 (31.4 to 54.7) |
| InternVL3.5-14B | 1 | 64.7 (58.5 to 70.8) | 64.7 (58.5 to 70.8) | 64.7 (58.8 to 70.5) |
| | 2 | 53.2 (46.4 to 60.0) | 53.7 (46.9 to 60.4) | 50.9 (45.3 to 56.6) |
| | 3 | 63.7 (55.8 to 71.6) | 65.2 (57.4 to 73.0) | 61.0 (54.5 to 67.4) |
| | 4 | 45.0 (32.1 to 58.0) | 47.5 (34.6 to 60.5) | 44.1 (34.2 to 54.1) |
| | 5 | 66.0 (57.2 to 74.8) | 68.6 (60.0 to 77.3) | 63.9 (57.6 to 70.1) |
| | 6 | 63.2 (49.8 to 76.5) | 50.0 (36.1 to 63.8) | 52.1 (42.5 to 61.7) |
| InternVL3.5-8B | 1 | 59.9 (53.6 to 66.2) | 59.5 (53.2 to 65.8) | 59.6 (53.3 to 65.9) |
| | 2 | 61.4 (54.8 to 68.1) | 64.9 (58.4 to 71.4) | 59.9 (54.5 to 65.3) |
| | 3 | 64.3 (56.5 to 72.2) | 62.9 (55.0 to 70.9) | 60.0 (53.5 to 66.5) |
| | 4 | 48.1 (35.1 to 61.0) | 51.4 (38.5 to 64.4) | 47.7 (37.2 to 58.1) |
| | 5 | 68.1 (59.4 to 76.8) | 67.7 (59.0 to 76.4) | 64.7 (57.7 to 71.7) |
| | 6 | 64.0 (50.7 to 77.3) | 47.9 (34.1 to 61.8) | 52.0 (42.5 to 61.5) |
| InternVL3.5-4B | 1 | 53.9 (47.5 to 60.3) | 53.9 (47.5 to 60.3) | 53.9 (47.3 to 60.4) |
| | 2 | 58.7 (52.0 to 65.5) | 55.0 (48.2 to 61.8) | 54.0 (48.4 to 59.6) |
| | 3 | 63.7 (55.8 to 71.6) | 60.4 (52.3 to 68.4) | 59.4 (53.2 to 65.5) |
| | 4 | 36.5 (24.1 to 49.0) | 31.7 (19.6 to 43.8) | 32.9 (22.1 to 43.8) |
| | 5 | 68.3 (59.6 to 76.9) | 66.7 (57.9 to 75.5) | 64.9 (57.8 to 72.0) |
| | 6 | 50.6 (36.7 to 64.5) | 39.5 (25.9 to 53.0) | 41.6 (31.4 to 51.8) |
| MedGemma-1.5-4B | 1 | 80.6 (75.5 to 85.7) | 58.2 (51.8 to 64.5) | 65.7 (61.1 to 70.2) |
| | 2 | 50.0 (43.2 to 56.8) | 45.6 (38.9 to 52.4) | 42.5 (37.2 to 47.8) |
| | 3 | 59.0 (50.9 to 67.0) | 57.2 (49.1 to 65.4) | 52.0 (46.7 to 57.4) |
| | 4 | 56.5 (43.6 to 69.4) | 45.1 (32.2 to 58.1) | 43.1 (36.0 to 50.2) |
| | 5 | 65.1 (56.2 to 74.0) | 68.3 (59.7 to 77.0) | 59.8 (53.7 to 65.9) |
| | 6 | 73.1 (60.8 to 85.4) | 44.1 (30.3 to 57.9) | 50.2 (41.5 to 58.8) |
| MedGemma-27B | 1 | 72.4 (66.7 to 78.2) | 62.3 (56.0 to 68.5) | 65.7 (60.5 to 70.8) |
| | 2 | 79.7 (74.2 to 85.2) | 48.1 (41.3 to 54.9) | 55.2 (50.6 to 59.8) |
| | 3 | 83.2 (77.1 to 89.4) | 51.7 (43.5 to 59.9) | 60.7 (55.7 to 65.7) |
| | 4 | 75.8 (64.7 to 86.9) | 36.2 (23.7 to 48.7) | 46.7 (39.0 to 54.4) |
| | 5 | 83.5 (76.6 to 90.4) | 61.2 (52.1 to 70.2) | 65.3 (59.7 to 70.8) |
| | 6 | 82.0 (71.3 to 92.7) | 34.9 (21.7 to 48.1) | 46.9 (38.9 to 54.9) |
| MedGemma-4B | 1 | 81.5 (76.5 to 86.5) | 71.1 (65.3 to 77.0) | 74.6 (70.0 to 79.1) |
| | 2 | 51.2 (44.4 to 58.0) | 48.4 (41.6 to 55.2) | 46.7 (41.3 to 52.0) |
| | 3 | 53.6 (45.4 to 61.8) | 63.2 (55.2 to 71.1) | 53.8 (47.8 to 59.7) |
| | 4 | 40.1 (27.4 to 52.8) | 46.4 (33.4 to 59.3) | 39.8 (31.2 to 48.3) |
| | 5 | 61.1 (52.0 to 70.2) | 73.5 (65.3 to 81.7) | 63.9 (56.9 to 71.0) |
| | 6 | 51.8 (38.0 to 65.7) | 46.3 (32.5 to 60.1) | 45.9 (35.7 to 56.1) |
| Qwen3.5-27B | 1 | 94.0 (90.9 to 97.0) | 94.0 (90.9 to 97.0) | 94.0 (90.5 to 97.4) |
| | 2 | 79.7 (74.2 to 85.1) | 61.2 (54.5 to 67.8) | 65.7 (60.8 to 70.6) |
| | 3 | 75.9 (68.9 to 82.9) | 56.0 (47.9 to 64.2) | 60.5 (54.8 to 66.2) |
| | 4 | 76.6 (65.6 to 87.6) | 50.5 (37.5 to 63.5) | 56.8 (48.4 to 65.3) |
| | 5 | 76.2 (68.3 to 84.1) | 65.0 (56.1 to 73.9) | 66.7 (60.1 to 73.3) |
| | 6 | 69.0 (56.2 to 81.8) | 47.5 (33.7 to 61.4) | 52.8 (42.7 to 63.0) |
| Qwen3.5-9B | 1 | 75.0 (69.4 to 80.6) | 74.8 (69.2 to 80.4) | 74.9 (69.4 to 80.3) |
| | 2 | 70.3 (64.1 to 76.6) | 58.6 (51.9 to 65.4) | 61.1 (56.2 to 65.9) |
| | 3 | 70.7 (63.2 to 78.1) | 64.1 (56.2 to 72.0) | 64.3 (58.7 to 69.8) |
| | 4 | 52.3 (39.4 to 65.3) | 44.0 (31.1 to 56.9) | 45.6 (36.3 to 55.0) |
| | 5 | 76.8 (68.9 to 84.6) | 69.0 (60.5 to 77.6) | 69.5 (63.5 to 75.4) |
| | 6 | 62.4 (49.0 to 75.8) | 45.8 (32.0 to 59.6) | 51.3 (40.7 to 61.9) |
| Qwen3.5-4B | 1 | 76.7 (71.3 to 82.2) | 76.7 (71.3 to 82.2) | 76.7 (71.2 to 82.2) |
| | 2 | 57.5 (50.7 to 64.2) | 59.2 (52.5 to 65.9) | 54.8 (49.5 to 60.1) |
| | 3 | 68.1 (60.4 to 75.8) | 55.1 (47.0 to 63.3) | 56.4 (50.6 to 62.2) |
| | 4 | 66.9 (54.7 to 79.1) | 50.1 (37.2 to 63.1) | 52.3 (44.0 to 60.7) |
| | 5 | 68.3 (59.6 to 76.9) | 70.2 (61.7 to 78.7) | 66.5 (59.6 to 73.3) |
| | 6 | 61.3 (47.8 to 74.8) | 46.5 (32.7 to 60.3) | 48.6 (38.2 to 59.0) |
| Random | 1 | 50.0 (43.6 to 56.4) | 38.1 (31.9 to 44.4) | 42.1 (36.9 to 47.3) |
| | 2 | 51.3 (44.5 to 58.1) | 43.5 (36.8 to 50.3) | 43.2 (38.4 to 48.0) |
| | 3 | 49.6 (41.4 to 57.9) | 48.4 (40.2 to 56.7) | 45.1 (40.5 to 49.8) |
| | 4 | 50.3 (37.3 to 63.3) | 45.2 (32.3 to 58.1) | 43.9 (35.1 to 52.6) |
| | 5 | 41.5 (32.3 to 50.6) | 47.9 (38.6 to 57.1) | 39.4 (33.3 to 45.4) |
| | 6 | 34.7 (21.5 to 47.9) | 30.1 (17.4 to 42.8) | 29.6 (20.6 to 38.6) |

**Table S3. Model performance under standard and no-video conditions.** Recall, precision, and F1 are reported as mean per–video–question scores with 95% confidence intervals. In the no-video condition, video frames were removed from the prompt while all other inputs remained identical. The random baseline, which uses neither video nor model inference, is included as a lower bound. Performance drops consistently across all models when video is withheld, confirming that the benchmark requires visual information and cannot be solved from language priors alone.

| | Recall (%) | | Precision (%) | | F1 (%) | |
|---|---|---|---|---|---|---|
| **Model** | **Standard** | **No Video** | **Standard** | **No Video** | **Standard** | **No Video** |
| GPT-5.2 | 59.5 (56.1 to 62.9) | 22.2 (19.4 to 25.1) | 63.8 (60.5 to 67.2) | 22.9 (19.9 to 25.8) | 59.9 (56.9 to 62.8) | 21.6 (19.0 to 24.3) |
| InternVL3.5-14B | 60.2 (56.8 to 63.6) | 47.9 (44.4 to 51.3) | 60.3 (56.9 to 63.7) | 42.5 (39.0 to 45.9) | 58.1 (55.2 to 61.0) | 43.1 (40.3 to 46.0) |
| InternVL3.5-8B | 61.6 (58.3 to 65.0) | 39.9 (36.5 to 43.3) | 61.3 (57.9 to 64.7) | 38.3 (34.9 to 41.7) | 59.1 (56.3 to 61.9) | 37.1 (34.2 to 40.1) |
| InternVL3.5-4B | 57.4 (54.0 to 60.9) | 36.8 (33.5 to 40.2) | 54.6 (51.2 to 58.1) | 36.4 (33.0 to 39.7) | 54.1 (51.2 to 57.1) | 35.1 (32.2 to 37.9) |
| MedGemma-1.5-4B | 64.5 (61.2 to 67.8) | 79.8 (77.0 to 82.6) | 54.4 (50.9 to 57.8) | 44.3 (40.9 to 47.8) | 53.8 (51.5 to 56.2) | 54.3 (52.1 to 56.4) |
| MedGemma-27B | 78.6 (75.8 to 81.5) | 64.9 (61.6 to 68.2) | 53.0 (49.5 to 56.5) | 58.2 (54.8 to 61.7) | 59.5 (57.1 to 61.9) | 57.2 (54.6 to 59.9) |
| MedGemma-4B | 61.0 (57.6 to 64.4) | 57.2 (53.8 to 60.7) | 60.8 (57.4 to 64.2) | 58.3 (54.9 to 61.8) | 57.9 (55.2 to 60.6) | 55.5 (52.7 to 58.3) |
| Qwen3.5-27B | 81.8 (79.1 to 84.5) | 55.4 (51.9 to 58.8) | 68.7 (65.5 to 71.9) | 54.1 (50.7 to 57.6) | 71.7 (69.4 to 74.0) | 53.2 (50.1 to 56.4) |
| Qwen3.5-9B | 70.9 (67.7 to 74.0) | 60.7 (57.3 to 64.1) | 63.9 (60.6 to 67.2) | 58.9 (55.5 to 62.4) | 65.1 (62.5 to 67.7) | 58.3 (55.3 to 61.2) |
| Qwen3.5-4B | 67.4 (64.1 to 70.6) | 41.5 (38.1 to 45.0) | 63.6 (60.3 to 67.0) | 42.2 (38.8 to 45.7) | 62.5 (59.6 to 65.4) | 40.6 (37.5 to 43.7) |
| Random | 48.2 (44.7 to 51.6) | | 42.7 (39.3 to 46.2) | | 41.9 (39.3 to 44.5) | |

**Figure S1. Performance by reasoning tier.** Mean per–video–question F1, precision, and recall are shown separately for lower-level questions (Levels 1–3) and higher-level questions (Levels 4–6), with 95% confidence intervals for each model. This figure collapses the six-level framework into two broader reasoning tiers and highlights the overall performance gap between easier perceptual questions and more demanding higher-order questions.

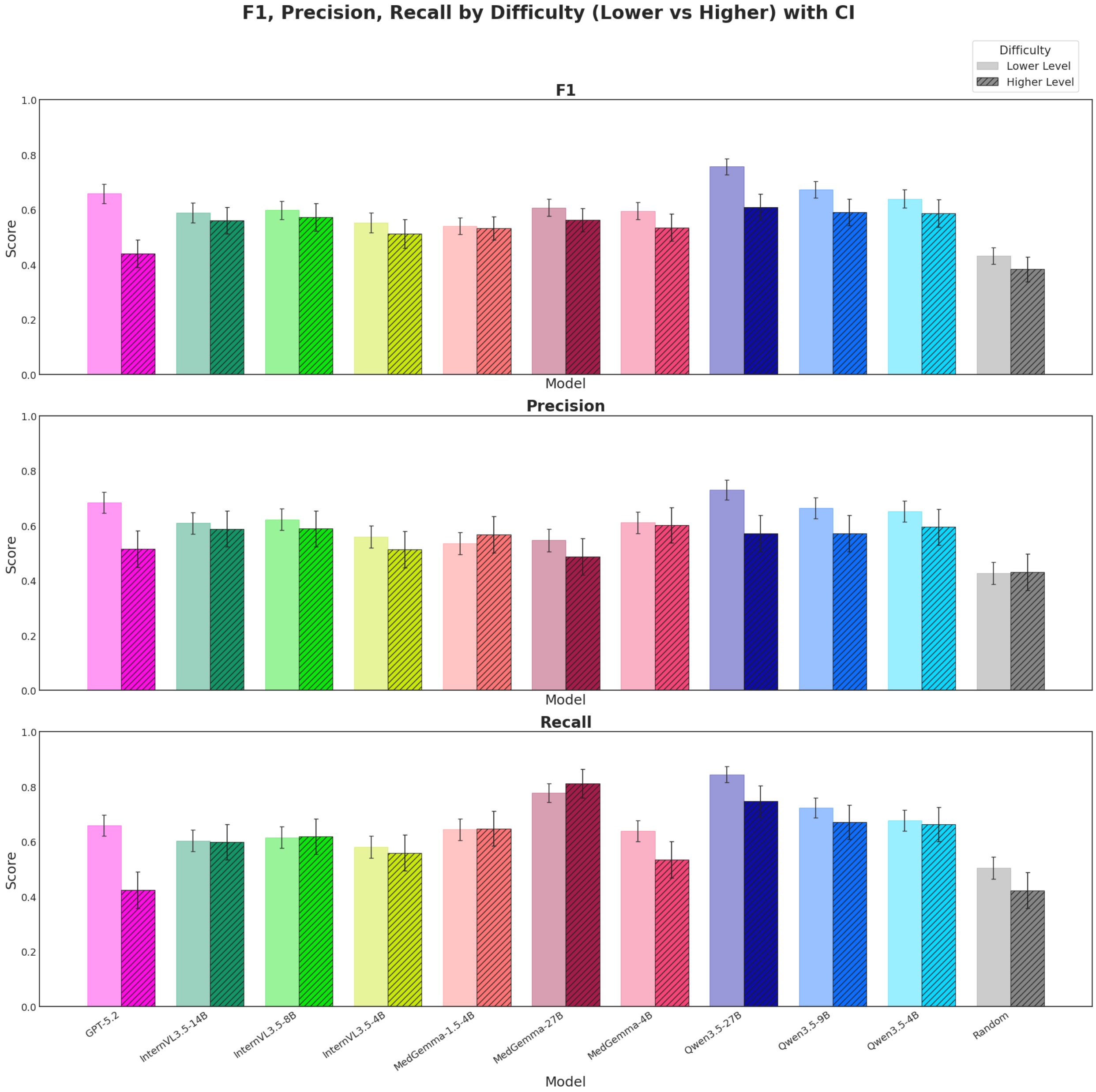

**Figure S2. Distribution of capsulorhexis clip lengths.** The upper panel shows clip duration for each included video, and the lower panel shows the overall distribution of clip lengths across the dataset. Across the 19 included videos, mean clip length was 37.19 seconds (SD, 7.28), with a minimum of 22.23 seconds and a maximum of 50.52 seconds.

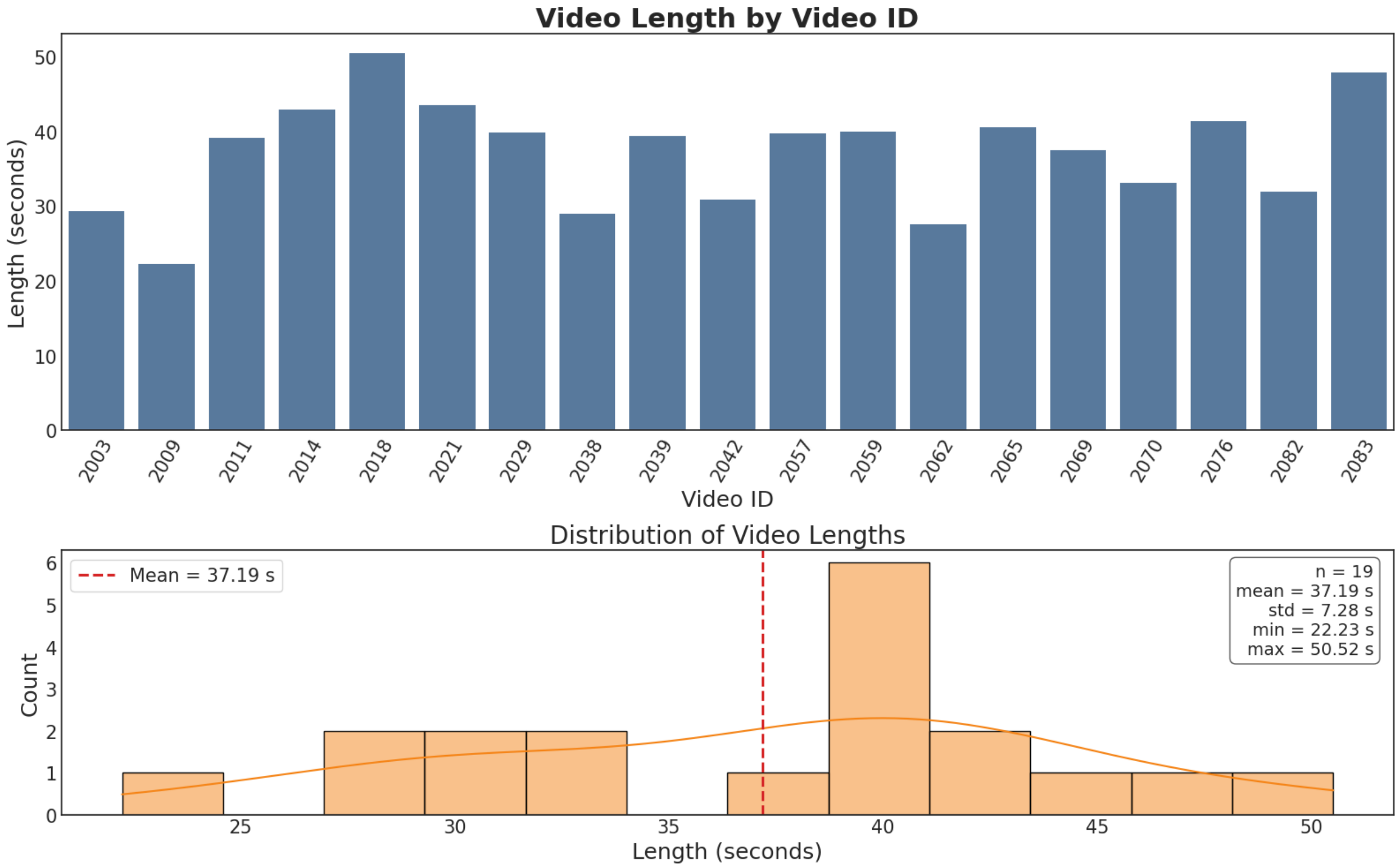